\RequirePackage[T1]{fontenc}
\documentclass[conference]{IEEEtran}

\IEEEoverridecommandlockouts

\usepackage{cite}
\usepackage{amsmath,amssymb,amsfonts}
\usepackage{graphicx}
\usepackage{textcomp}
\usepackage{xcolor}
\usepackage{booktabs}
\usepackage{array}
\usepackage{tabularx}
\usepackage{pifont}
\usepackage{url}
\usepackage{pgfplots}
\pgfplotsset{compat=1.18}

\definecolor{ColomboBlue}{RGB}{68,114,196}
\definecolor{JaffnaRed}{RGB}{237,65,54}
\definecolor{MuslimGold}{RGB}{255,192,0}
\definecolor{UpcountryGreen}{RGB}{67,160,71}

\usepackage{iftex}
\ifXeTeX
  \usepackage{fontspec}
  \IfFileExists{NotoSerifTamil-Regular.ttf}{%
    \newfontfamily\tamilfont[
      Path=./,
      Script=Tamil,
      Scale=1.0,
      UprightFont=NotoSerifTamil-Regular.ttf,
      BoldFont=NotoSerifTamil-Bold.ttf
    ]{NotoSerifTamil-Regular.ttf}
  }{%
    \newfontfamily\tamilfont[
      Path=./,
      Script=Tamil,
      Scale=1.0,
      UprightFont=NotoSansTamil-Regular.ttf,
      BoldFont=NotoSansTamil-Bold.ttf
    ]{NotoSansTamil-Regular.ttf}
  }
  \newcommand{\ta}[1]{{\tamilfont #1}}
\else
  \PackageError{TamilSupport}
    {This manuscript requires XeLaTeX}
    {Select XeLaTeX as the compiler. All required fonts are bundled.}
\fi

\newcommand{\cmark}{\ding{51}}
\newcommand{\xmark}{\ding{55}}

\usepackage[hidelinks]{hyperref}

\begin{document}

\title{A Controlled Dialect-Aware Benchmark for Sri Lankan Tamil Low-Resource ASR}

\author{
\IEEEauthorblockN{
Bhaveenthan Kajanikanth\IEEEauthorrefmark{1},
Uthayasanker Thayasivam\IEEEauthorrefmark{2}
}
\IEEEauthorblockA{
\IEEEauthorrefmark{1}
Department of Computer Engineering,\\
University of Peradeniya, Sri Lanka
}
\IEEEauthorblockA{
\IEEEauthorrefmark{2}
Department of Computer Science \& Engineering,\\
University of Moratuwa, Sri Lanka
}
}

\maketitle

\begin{abstract}
This paper presents a controlled dialect-aware word-level benchmark for
evaluating automatic speech recognition (ASR) systems on Sri Lankan Tamil
speech. The benchmark comprises 2,800 isolated-word recordings from 140
native speakers representing four target dialect groups: Colombo, Jaffna,
Upcountry, and Muslim Tamil. Each speaker recorded 20 words selected from a
linguistically informed vocabulary covering diverse lexical and phonological
patterns. Five multilingual ASR models, including Whisper, XLSR-53, and
MMS-based systems, were fully fine-tuned and evaluated using Character Error
Rate (CER). Under the controlled fine-tuning protocol, Whisper-Medium achieved
the lowest overall CER, while dialect-wise evaluation showed larger descriptive
variation than gender-wise evaluation. Although modest in scale and limited
to isolated-word speech, the resource is intended as a controlled
pronunciation-sensitive benchmark rather than a substitute for sentence-level
or conversational ASR corpora. It provides an initial resource for studying
dialect-sensitive multilingual ASR behaviour in Sri Lankan Tamil.
\end{abstract}


\section{Introduction}

Speech corpora are essential resources for technologies such as automatic
speech recognition (ASR), speech synthesis, and spoken language understanding.
While most publicly available datasets focus on sentence-level or continuous
speech, word-level corpora remain comparatively underexplored. Isolated-word
recordings provide controlled phonological units for studying pronunciation,
linguistic variation, and acoustic patterns, particularly in low-resource
settings where large-scale annotation and data collection can be challenging
\cite{le2021keyword,bird2020sparse}.

Tamil, spoken by approximately 85--90 million people worldwide, remains
underrepresented in publicly available speech resources
\cite{eberhard2025ethnologue,javed2021nextbillion}. Existing Tamil corpora
are predominantly sentence-level datasets \cite{madhavaraj2022mile}.
Word-level recordings provide a complementary setting in which pronunciation
and recognition behaviour can be examined with reduced influence from
sentence context, coarticulation, and language-model effects.

Dialectal diversity introduces an additional challenge for Tamil ASR.
Sri Lankan Tamil exhibits substantial regional and social variation, including
distinctions involving Jaffna, Upcountry, and Muslim Tamil varieties
\cite{davis2012jaffna}. In this benchmark, speakers are grouped into four
target categories: Colombo, Jaffna, Upcountry, and Muslim Tamil. Existing
Tamil speech resources are largely dominated by Indian Tamil varieties and
provide limited coverage of Sri Lankan Tamil speech
\cite{javed2021nextbillion}. Consequently, multilingual ASR behaviour across
Sri Lankan Tamil dialect groups remains insufficiently explored.

Recent multilingual ASR models such as wav2vec~2.0/XLSR-53, MMS, and
Whisper have substantially improved low-resource speech recognition through
self-supervised, massively multilingual, and weakly supervised training
strategies \cite{conneau2021xlsr,pratap2024mms,radford2023whisper}.
Nevertheless, meaningful dialect-aware evaluation depends on resources that
explicitly represent regional linguistic variation.

Motivated by these gaps, this work introduces a controlled dialect-aware
word-level benchmark for Sri Lankan Tamil collected from 140 native speakers
representing four dialect groups: Colombo, Jaffna, Upcountry, and Muslim
Tamil. Using this resource, five multilingual ASR models are fully fine-tuned
and evaluated using Character Error Rate (CER). In addition to overall
recognition performance, the study examines dialect-wise and gender-wise
variation to investigate how multilingual ASR systems respond to variation
within Sri Lankan Tamil speech.

\section{Related Work}

Sentence-level corpora have played a central role in the development of
large-scale ASR systems, whereas isolated word-level datasets remain
comparatively less common despite their usefulness for keyword spotting,
lexicon development, and phonetic variation analysis
\cite{le2021keyword,bird2020sparse}. High-resource languages benefit from
large speech resources such as LibriSpeech, which contains approximately
1,000 hours of English audiobook speech \cite{panayotov2015librispeech},
and Mozilla Common Voice, which provides crowd-sourced multilingual
sentence-level recordings \cite{ardila2020commonvoice}. Multilingual
LibriSpeech (MLS) provides additional large-scale multilingual read speech
\cite{pratap2020mls}.

Existing Tamil speech resources include Common Voice Tamil
\cite{ardila2020commonvoice}, OpenSLR Tamil SLR65 \cite{openslr65}, and
the IISc--MILE Tamil ASR corpus \cite{madhavaraj2022mile}. These resources
primarily consist of sentence-level or read-speech recordings and do not
provide a dedicated word-level benchmark with explicit Sri Lankan Tamil
dialect annotations and speaker-level metadata.

\begin{table*}[!t]
\caption{Comparison of major publicly available Tamil speech corpora with respect to speaker metadata, dialect annotation, word-level speech support, and coverage of Sri Lankan Tamil (SL Tamil). Sizes correspond to the cited releases.}
\label{tab:tamil_corpora_compact}
\centering
\small
\setlength{\tabcolsep}{3.0pt}
\renewcommand{\arraystretch}{1.08}

\begin{tabular}{p{2.8cm} p{1.7cm} c c c p{1.45cm} c c}
\toprule
\textbf{Corpus} &
\textbf{Size (Tamil)} &
\textbf{ID} &
\textbf{Gen.} &
\textbf{Age} &
\textbf{Dialect Labels} &
\textbf{Word-Level} &
\textbf{SL Tamil} \\
\midrule

Common Voice (ta, v6.1) \cite{ardila2020commonvoice,changrampadi2022tamil}
& 24 h total (14 h val.)
& \cmark & \cmark & \cmark
& Partial
& \xmark & \xmark \\

OpenSLR65 Tamil \cite{openslr65}
& 7 h (50 speakers)
& \cmark & \cmark & \xmark
& \xmark
& \xmark & \xmark \\

IISc--MILE Tamil (SLR127) \cite{madhavaraj2022mile}
& 150 h read
& \cmark & \xmark & \xmark
& \xmark
& \xmark & \xmark \\

Shrutilipi (Tamil) \cite{bhogale2023shrutilipi}
& Hundreds h
& \xmark & \xmark & \xmark
& \xmark
& \xmark & \xmark \\

IndicVoices (Tamil) \cite{javed2024indicvoices}
& Not reported separately
& \cmark & \cmark & \cmark
& Regional metadata
& \xmark & \xmark \\

\textbf{This Work}
& \textbf{2 h (140 speakers)}
& \textbf{\cmark}
& \textbf{\cmark}
& \textbf{\cmark}
& \textbf{Explicit (4 dialects)}
& \textbf{\cmark}
& \textbf{\cmark} \\

\bottomrule
\end{tabular}
\end{table*}

Prior studies have shown that regional and dialectal variation is often
underrepresented in Indic speech corpora, which can limit ASR robustness
across speaker populations
\cite{javed2021nextbillion,javed2024indicvoices}. Although Tamil variety-related NLP research exists, including work on
code-mixed Dravidian text and Literary-versus-Spoken Tamil classification
\cite{chakravarthi2021dravidian,prasanna2023irumozhi}, publicly available
speech resources covering Sri Lankan Tamil dialects remain limited.
Consequently, the effect of Sri Lankan Tamil dialectal variation on
multilingual ASR systems has received relatively little attention.

Multilingual ASR models such as wav2vec~2.0/XLSR-53, MMS, and Whisper have
demonstrated strong cross-lingual transfer capabilities
\cite{baevski2020wav2vec,conneau2021xlsr,pratap2024mms,radford2023whisper}.
However, strong multilingual performance at the language level does not
necessarily imply uniform performance across dialect groups, particularly
for underrepresented varieties. The proposed resource therefore serves as
a controlled pronunciation-sensitive and dialect-aware evaluation benchmark
rather than a large-scale ASR training corpus.

\section{Dataset Development}

This section describes the development of the proposed Sri Lankan Tamil
word-level benchmark through speaker selection, linguistically informed word
selection, and a structured recording protocol.

\subsection{Selection of Speakers}

The dataset was collected from volunteer students aged 15--18 years from
schools across multiple districts of Sri Lanka. Dialect labels were assigned
through participant self-identification. This operationalization is consistent
with sociolinguistic approaches that analyze variation in relation to speaker
communities and social categories~\cite{labov1972,eckert2012}. Speakers
represented four target Sri Lankan Tamil dialect groups, enabling dialect-wise
ASR evaluation.

School-level permission was obtained before data collection. Because
participants were 15--18 years old, parent or guardian consent and participant
assent were obtained prior to recording, and participation was voluntary.
No names or other direct personal identifiers were stored. Only study-relevant
metadata, including age, gender, and dialect labels, were retained, and all
recordings were associated with anonymized speaker identifiers during
analysis and dataset preparation.

\subsection{Selection of Words}

Tamil lexical items are commonly classified into nouns
(\textit{peyar}), verbs (\textit{vinai}), modifiers such as adjectives
and adverbs (\textit{peyaradai}, \textit{vinaiyatai}), and function
words or particles (\textit{itaiccol})%
~\cite{sarveswaran2024,nuhman1999grammar,lehmann1989}.

A vocabulary of 100 words was selected to provide linguistically diverse
Tamil word forms with broad coverage of common lexical, phonological, and
morphological patterns. The selected vocabulary was cross-checked against
publicly available Tamil textual resources, including the Tamil Virtual
Academy Corpus Bank~\cite{tva_corpus} and Project Madurai~\cite{project_madurai},
to verify their occurrence in established Tamil textual collections.

The resulting word list contains simple and derived nouns, inflected verbs,
modifiers, reduplicated forms, and compound expressions that introduce
sandhi environments and consonant combinations commonly found in Tamil.
This selection provides a controlled lexical set for comparing pronunciation
variation across dialect groups.

\subsection{Recording Protocol and Data Curation}

Recordings were conducted in a quiet studio environment using high-quality
equipment at 48\,kHz. Participants were instructed to pronounce each word
naturally using their everyday dialectal style rather than a formal reading
style. Sessions were supervised to maintain recording quality and consistency.
Speakers were allowed to repeat a word once when necessary, and recording
levels were adjusted to account for differences in loudness and microphone
distance.

Each participant recorded 20 words from the 100-word vocabulary. This design
balanced speaker diversity and recording effort while ensuring that all
vocabulary items were represented across multiple speakers and dialect groups.

\section{Dataset Statistics}

The dataset contains 140 speakers, including 66 male and 74 female speakers.
Each speaker contributed 20 utterances, resulting in 2,800 word-level
recordings and approximately two hours of speech.

\begin{table}[!t]
\caption{Summary statistics of the proposed Sri Lankan Tamil word-level benchmark.}
\label{tab:dataset_summary}
\centering
\small
\setlength{\tabcolsep}{5pt}
\renewcommand{\arraystretch}{1.05}
\begin{tabular}{ll}
\toprule
\textbf{Statistic} & \textbf{Value} \\
\midrule
Language variety & Sri Lankan Tamil \\
Speech type & Isolated word-level speech \\
Speakers & 140 \\
Male / Female speakers & 66 / 74 \\
Dialect labels & 4 \\
Vocabulary size & 100 words \\
Average utterances per speaker & 20 \\
Total utterances & 2,800 \\
Total duration & Approximately 2 hours \\
Recording rate & 48\,kHz \\
\bottomrule
\end{tabular}
\end{table}

Although modest in duration, the dataset is intended as a controlled
word-level evaluation benchmark rather than a large-scale ASR training
resource. Its primary value lies in explicit dialect annotations and
controlled lexical coverage, enabling focused analysis of
pronunciation-sensitive ASR behaviour.

\begin{figure}[!t]
\centering
\begin{tikzpicture}
\begin{axis}[
    width=\columnwidth,
    height=5.2cm,
    ybar,
    bar width=22pt,
    ymin=0,
    ymax=50,
    ytick={0,10,20,30,40,50},
    symbolic x coords={Muslim,Upcountry,Jaffna,Colombo},
    xtick=data,
    tick label style={font=\footnotesize},
    ymajorgrids=true,
    grid style={gray!30},
    axis x line*=bottom,
    axis y line*=left,
    enlarge x limits=0.22,
    nodes near coords,
    nodes near coords style={
        font=\bfseries\Large,
        color=white,
        anchor=center,
        yshift=-22pt
    },
    every node near coord/.append style={
        /pgf/number format/fixed
    },
    point meta=explicit symbolic,
]
\addplot[
    fill=gray!70,
    draw=black
] coordinates {
    (Muslim,25) [25]
    (Upcountry,27) [27]
    (Jaffna,42) [42]
    (Colombo,46) [46]
};
\end{axis}
\end{tikzpicture}
\caption{Distribution of speakers across Sri Lankan Tamil dialect groups.}
\label{fig:dialect_distribution}
\end{figure}
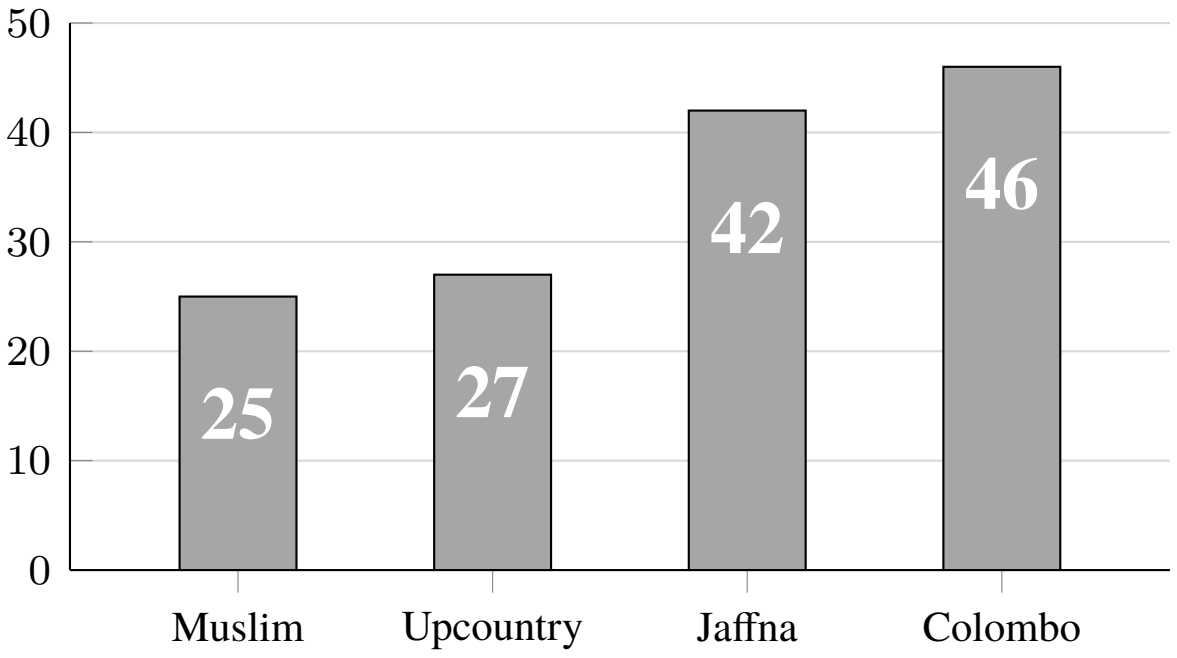

Fig.~\ref{fig:dialect_distribution} shows the distribution of speakers
across the four dialect groups. The distribution reflects voluntary
participation while ensuring representation from all target dialects.

The resulting benchmark provides explicit dialect labels, speaker-level
metadata, and representation from all four target dialect groups for
investigating dialect-sensitive multilingual ASR behaviour.

\subsection{Dataset Availability}

The dataset is being prepared for research release within the scope permitted
by participant consent and applicable data-sharing requirements. Released
data will use anonymized speaker identifiers and only the metadata necessary
for research use. Accompanying resources are intended to include the word
list, permitted speaker metadata, speaker-independent data splits, and
evaluation scripts. Because speech recordings constitute sensitive biometric
data, the final release will follow the approved consent and data-sharing
conditions.

\section{Experimental Setup}

The dataset was divided using a speaker-independent split so that no speaker
appeared in more than one subset, preventing speaker overlap between training
and evaluation. Dialect and gender distributions were preserved where
possible, resulting in 98 training speakers, 21 validation speakers, and
21 test speakers, corresponding to approximately 1,960, 420, and 420
utterances, respectively. All recordings were converted to mono and
resampled to 16\,kHz prior to training and evaluation.

Five pretrained multilingual ASR models were evaluated: Whisper-Small,
Whisper-Medium, Whisper-Large-v3, XLSR-53 wav2vec~2.0, and MMS-1B.
These models represent encoder--decoder weakly supervised systems,
self-supervised acoustic representation models, and massively multilingual
speech models \cite{radford2023whisper,conneau2021xlsr,pratap2024mms}.

All models were fully fine-tuned on the proposed benchmark. No LoRA,
adapter-based, or other parameter-efficient fine-tuning approaches were
used. Training employed AdamW optimization, validation-CER-based checkpoint
selection, and FP16 precision when GPU support was available.

\begin{table}[!t]
\caption{Model-specific full fine-tuning settings. LR denotes learning rate and Eff. Batch denotes effective batch size.}
\label{tab:model_training_settings}
\centering
\small
\setlength{\tabcolsep}{4pt}
\renewcommand{\arraystretch}{1.05}
\begin{tabular}{p{2.2cm} c c c}
\toprule
\textbf{Model} & \textbf{LR} & \textbf{Eff. Batch} & \textbf{Steps} \\
\midrule
Whisper-Small & $1\times10^{-5}$ & 16 & 1000 \\
Whisper-Medium & $1\times10^{-5}$ & 16 & 800 \\
Whisper-Large-v3 & $1\times10^{-5}$ & 16 & 1000 \\
XLSR-53 & $3\times10^{-4}$ & 16 & 1000 \\
MMS-1B & $3\times10^{-4}$ & 16 & 1000 \\
\bottomrule
\end{tabular}
\end{table}

For Whisper-Small and Whisper-Large-v3, the per-device batch size was 4
with gradient accumulation over four steps. Whisper-Medium used a batch
size of 1 with gradient accumulation over sixteen steps due to GPU memory
limitations, maintaining the same effective batch size. XLSR-53 and MMS-1B
used the same speaker-independent split, validation-based checkpoint
selection, and CER-based evaluation procedure.

Performance was evaluated using Character Error Rate (CER), which is
particularly suitable for isolated-word speech because recognition errors
are reflected through character-level substitutions, deletions, and
insertions:

\begin{equation}
CER = \frac{S + D + I}{N},
\label{eq:cer}
\end{equation}

where $S$, $D$, $I$, and $N$ denote substitutions, deletions, insertions,
and the number of reference characters, respectively. Overall, dialect-wise,
and gender-wise CER were computed.

Formal statistical significance testing was not conducted, as the primary
objective of this study was benchmark construction and comparative evaluation.
The reported group differences are therefore interpreted descriptively.

As an additional reliability check, the three Whisper models were evaluated
in a zero-shot setting on the same test data before adaptation. Whisper-Small,
Whisper-Medium, and Whisper-Large-v3 obtained CER values of 1.258, 0.669,
and 0.275, respectively, compared with 0.0443, 0.0138, and 0.1696 after
fine-tuning. Thus, Whisper-Large-v3 achieved the lowest zero-shot CER,
whereas Whisper-Medium achieved the lowest CER after adaptation. This
suggests model-specific sensitivity to the small-data fine-tuning protocol
rather than a general model-size effect.

We additionally performed an acoustic-only sanity check to examine whether
word identity could be recovered without an autoregressive text decoder.
Representations from a frozen wav2vec2-base acoustic encoder were classified
using a balanced Ridge classifier, which achieved 41.67\% accuracy and
41.65\% macro-F1. This provides complementary evidence that lexical identity
is recoverable from acoustic representations, although the classifier is not
intended as a competitive ASR baseline.

\section{Results and Analysis}

Table~\ref{tab:overall_cer} presents the overall CER obtained by the evaluated
multilingual ASR models. Whisper-Medium achieved the lowest CER of 0.0138,
followed by XLSR-53 and Whisper-Small. MMS-1B and Whisper-Large-v3 produced
higher post-fine-tuning error rates.

\begin{table}[!t]
\caption{Overall CER results of evaluated ASR models. Lower CER indicates better performance.}
\label{tab:overall_cer}
\centering
\small
\begin{tabular}{lc}
\toprule
\textbf{Model} & \textbf{Overall CER} \\
\midrule
Whisper-Medium & 0.0138 \\
XLSR-53 & 0.0339 \\
Whisper-Small & 0.0443 \\
MMS-1B & 0.1041 \\
Whisper-Large-v3 & 0.1696 \\
\bottomrule
\end{tabular}
\end{table}

Whisper-Medium reduced CER by approximately 59\% relative to XLSR-53 and
by approximately 92\% relative to Whisper-Large-v3 under the present
fine-tuning configuration. However, the zero-shot results showed the
opposite ordering between Whisper-Medium and Whisper-Large-v3. The
post-fine-tuning comparison should therefore be interpreted as
model-specific adaptation sensitivity under the chosen protocol rather
than as a general model-size effect. XLSR-53 also remained competitive,
indicating that self-supervised acoustic representations continue to be
effective for low-resource word-level speech recognition
\cite{conneau2021xlsr}.

\subsection{Dialect-wise Performance}

\begin{figure}[!t]
\centering
\begin{tikzpicture}
\begin{axis}[
    width=\columnwidth,
    height=5.8cm,
    ybar,
    bar width=4.5pt,
    ymin=0,
    ymax=0.20,
    ytick={0,0.05,0.10,0.15,0.20},
    yticklabels={0,0.05,0.10,0.15,0.20},
    ymajorgrids=true,
    grid style={gray!30},
    axis x line*=bottom,
    axis y line*=left,
    enlarge x limits=0.15,
    xtick={1,2,3,4,5},
    xticklabels={
        whisper\_medium,
        xlsr,
        whisper\_small,
        mms\_1b,
        whisper\_large
    },
    xticklabel style={
        font=\footnotesize,
        rotate=20,
        anchor=north east
    },
    tick label style={font=\footnotesize},
    legend style={
        at={(0.5,1.03)},
        anchor=south,
        legend columns=4,
        draw=none,
        font=\footnotesize
    },
]

\addplot+[
    ybar,
    bar shift=-7.5pt,
    fill=blue!70,
    draw=black
] coordinates {
    (1,0.015)
    (2,0.044)
    (3,0.046)
    (4,0.108)
    (5,0.154)
};

\addplot+[
    ybar,
    bar shift=-2.5pt,
    fill=red!75,
    draw=black
] coordinates {
    (1,0.014)
    (2,0.033)
    (3,0.056)
    (4,0.106)
    (5,0.185)
};

\addplot+[
    ybar,
    bar shift=2.5pt,
    fill=orange!90!yellow,
    draw=black
] coordinates {
    (1,0.009)
    (2,0.014)
    (3,0.025)
    (4,0.081)
    (5,0.180)
};

\addplot+[
    ybar,
    bar shift=7.5pt,
    fill=green!65!black,
    draw=black
] coordinates {
    (1,0.006)
    (2,0.012)
    (3,0.009)
    (4,0.091)
    (5,0.168)
};

\legend{Colombo,Jaffna,Muslim,Upcountry}

\end{axis}
\end{tikzpicture}
\caption{Dialect-wise CER for the evaluated ASR models. Lower CER indicates better recognition performance.}
\label{fig:dialect_cer}
\end{figure}
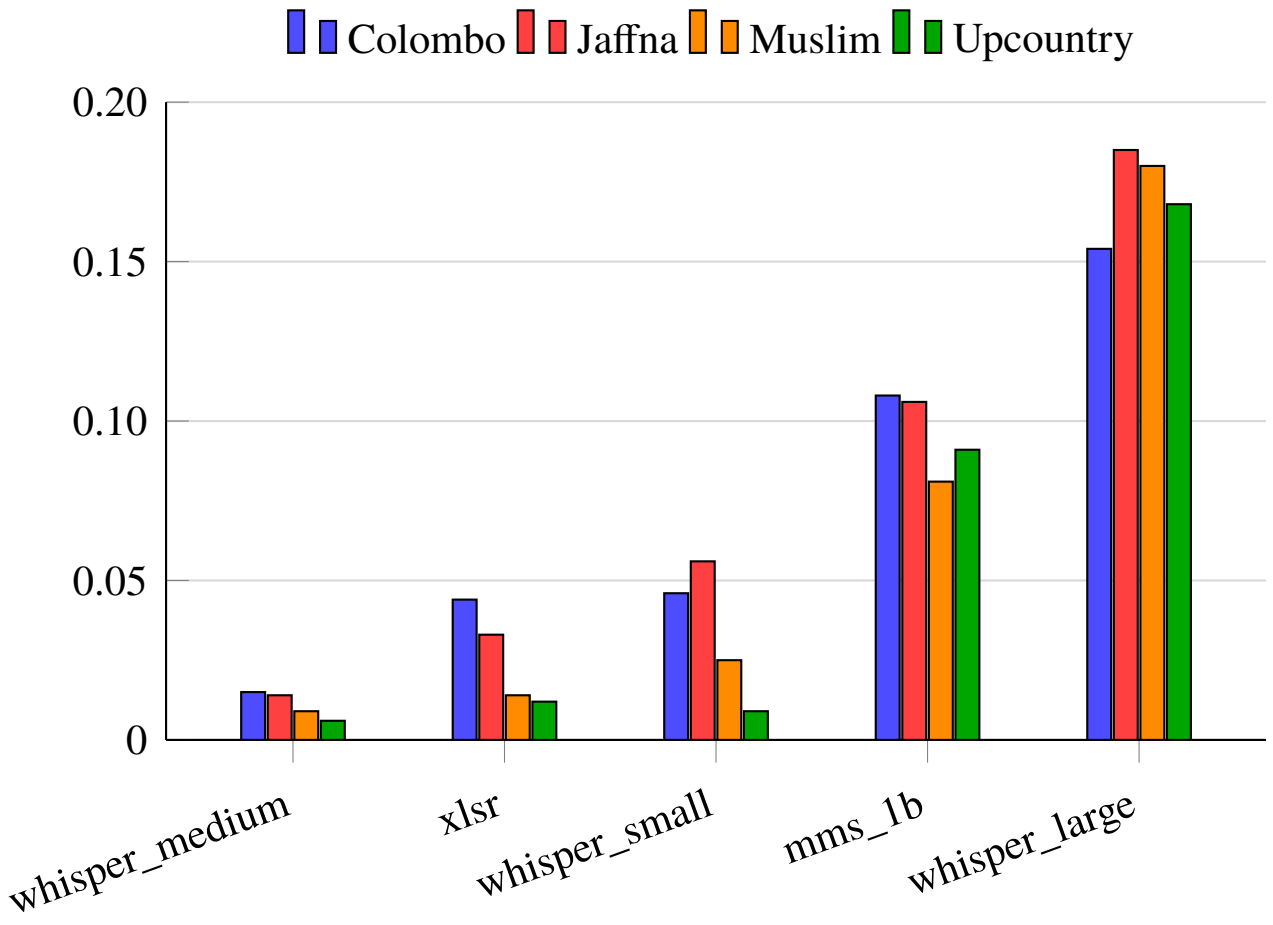

Fig.~\ref{fig:dialect_cer} shows CER values across the four dialect groups.
Whisper-Medium achieved the lowest CER across all dialects, while XLSR-53
and Whisper-Small maintained comparatively stable performance. MMS-1B and
Whisper-Large-v3 showed higher error rates.

Several consistent patterns are visible across the evaluated models.
Upcountry Tamil produced the lowest CER for every model, while Colombo and
Jaffna Tamil generally resulted in higher error rates. The recurrence of
this trend across multiple architectures suggests that the differences are
not restricted to a single ASR model.

Whisper-Medium showed the smallest variation across dialect groups, whereas
Whisper-Large-v3 exhibited larger post-adaptation variation. However, the
present experiments do not establish the acoustic or linguistic causes of
these differences. Future work may investigate whether vowel realization,
retroflex articulation, speech rhythm, lexical composition, or representation
in multilingual pretraining data contribute to the observed gaps.

\subsection{Gender-wise Performance}

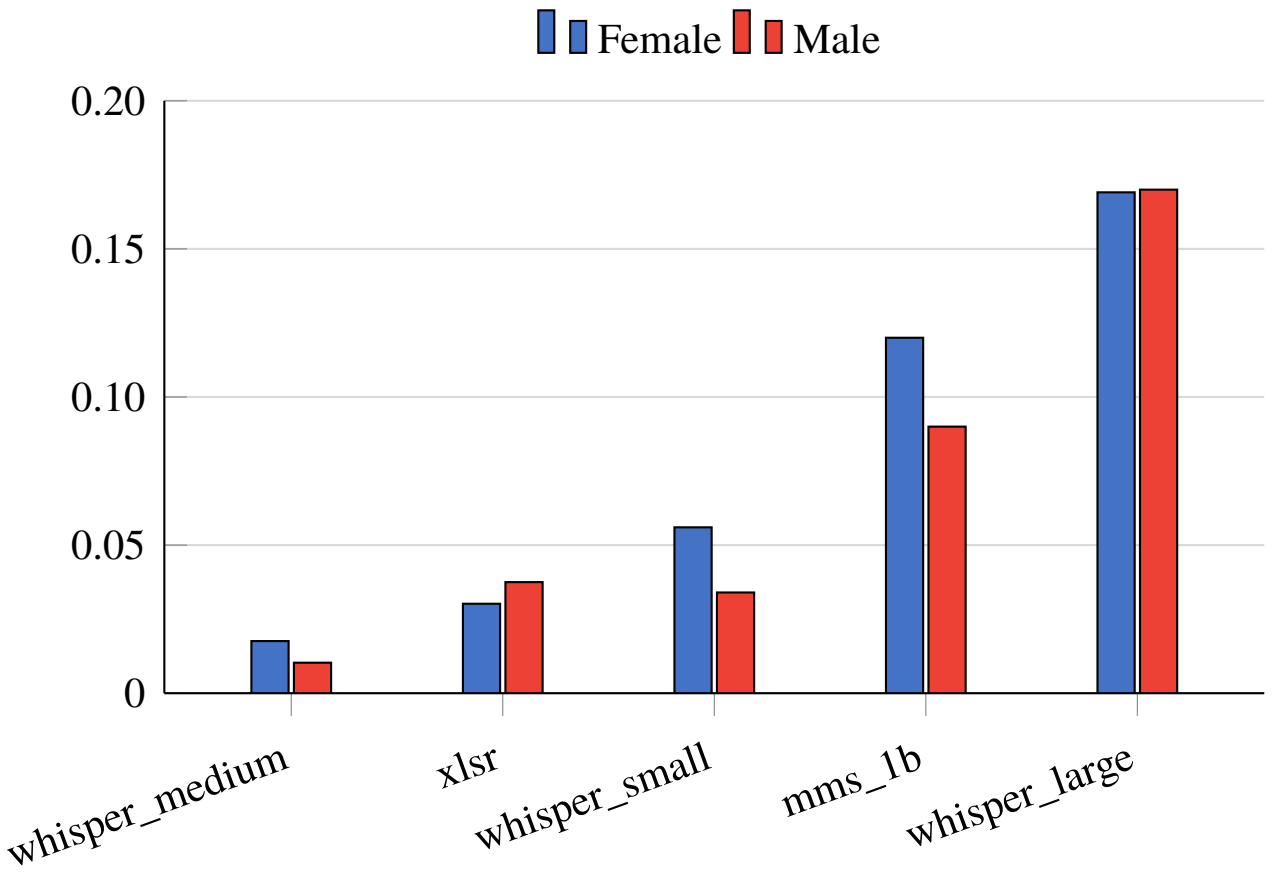
\begin{figure}[!t]
\centering
\begin{tikzpicture}
\begin{axis}[
    width=\columnwidth,
    height=5.5cm,
    ybar,
    bar width=7pt,
    ymin=0,
    ymax=0.20,
    ytick={0,0.05,0.10,0.15,0.20},
    yticklabels={0,0.05,0.10,0.15,0.20},
    ymajorgrids=true,
    grid style={gray!30},
    axis x line*=bottom,
    axis y line*=left,
    enlarge x limits=0.15,
    xtick={1,2,3,4,5},
    xticklabels={
        whisper\_medium,
        xlsr,
        whisper\_small,
        mms\_1b,
        whisper\_large
    },
    xticklabel style={
        font=\footnotesize,
        rotate=20,
        anchor=north east
    },
    tick label style={font=\footnotesize},
    legend style={
        at={(0.5,1.03)},
        anchor=south,
        legend columns=2,
        draw=none,
        font=\footnotesize
    }
]

\addplot+[
    ybar,
    bar shift=-4pt,
    fill=ColomboBlue,
    draw=black
] coordinates {
    (1,0.0176)
    (2,0.0302)
    (3,0.0560)
    (4,0.1200)
    (5,0.1691)
};

\addplot+[
    ybar,
    bar shift=4pt,
    fill=JaffnaRed,
    draw=black
] coordinates {
    (1,0.0103)
    (2,0.0375)
    (3,0.0340)
    (4,0.0900)
    (5,0.1700)
};

\legend{Female,Male}

\end{axis}
\end{tikzpicture}
\caption{Gender-wise CER for the evaluated ASR models. Lower CER indicates better recognition performance.}
\label{fig:gender_cer}
\end{figure}

Fig.~\ref{fig:gender_cer} shows CER results across male and female speakers.
Whisper-Medium obtained the lowest CER for both groups, while XLSR-53 also
maintained relatively balanced performance. Whisper-Large-v3 produced almost
identical CER values across genders, whereas MMS-1B showed a larger
difference.

Compared with dialect-wise variation, gender-wise differences were relatively
small across most models. Whisper-Large-v3 produced nearly identical CER
values for male and female speakers, while Whisper-Medium and XLSR-53 showed
only minor differences. MMS-1B exhibited the largest gender gap.

For Whisper-Medium, the difference between the highest and lowest
dialect-specific CER values shown in Fig.~\ref{fig:dialect_cer} was 0.0090
(0.0060--0.0150), whereas the corresponding gender-wise difference was 0.0073
(0.0103--0.0176). The observed dialect-wise range was therefore approximately
1.2$\times$ larger.
Since formal significance testing was not conducted, this comparison should
be interpreted descriptively rather than as evidence of a causal or
statistically significant effect.

\subsection{Key Findings}

Four main findings emerge from the results. First, Whisper-Medium achieved
the lowest overall, dialect-wise, and gender-wise CER under the controlled
fine-tuning protocol. Second, the zero-shot and fine-tuned Whisper results
show model-dependent adaptation behaviour: Whisper-Large-v3 was strongest
before adaptation, whereas Whisper-Medium achieved the lowest CER after
fine-tuning. Third, XLSR-53 remained competitive, highlighting the value of
self-supervised acoustic pretraining for pronunciation-focused low-resource
recognition. Finally, consistent dialect-wise performance differences were
observed across the evaluated systems, showing that the proposed benchmark
can expose dialect-sensitive ASR behaviour that may be obscured by
language-level evaluation alone.

\section{Error Analysis}

To better understand recognition failures, a qualitative analysis of model
outputs was conducted across dialect groups and word categories.
Table~\ref{tab:error_analysis} summarizes the main error patterns observed
in the generated transcriptions. XLSR-53 is not included in the table
because its detailed transcription outputs were produced separately.

Whisper-Medium produced the most stable transcriptions across dialect
speakers, consistent with its lowest CER in the quantitative evaluation.
Whisper-Small also generated relatively accurate outputs but occasionally
produced substitution errors for compound words and dialect-specific
pronunciations. Whisper-Large-v3 showed more incomplete outputs and word
truncations after adaptation.

Several errors were observed in morphologically complex and compound Tamil
words. For example, \ta{ஈச்சம் பழம்} being recognized as
\ta{ஈசம் பழம்} indicates difficulty with consonant combinations and
geminated sounds, while \ta{அழைத்துவிட்டான்} being shortened to
\ta{அழைத்தான்} suggests omission of suffix-level speech units.

\begin{table}[t]
\centering
\small
\caption{Representative transcription error patterns observed in multilingual ASR outputs.}
\label{tab:error_analysis}
\renewcommand{\arraystretch}{1.15}
\setlength{\tabcolsep}{2pt}
\begin{tabular}{>{\raggedright\arraybackslash}p{1.5cm}
                >{\raggedright\arraybackslash}p{2.35cm}
                >{\raggedright\arraybackslash}p{2.32cm}
                >{\raggedright\arraybackslash}p{2.05cm}}
\toprule
\textbf{Type} & \textbf{Reference} & \textbf{Output} & \textbf{Interpretation} \\
\midrule

Gemination
& \ta{ஈச்சம் பழம்}
& \ta{ஈசம் பழம்}
& Consonant weakening \\

Suffix omission
& \ta{அழைத்து
விட்டான்}
& \ta{அழைத்தான்}
& Suffix deleted \\

Compound truncation
& \ta{மன நிலை}
& \ta{மன நில்}
& Partial recognition \\

Final deletion
& \ta{வெட்டுப்புலி}
& \ta{வெட்டுப்புல்}
& Final segment removed \\

Word shortening
& \ta{பூங்காவனம்}
& \ta{பூங்கானம்}
& Internal deletion \\

\bottomrule
\end{tabular}
\end{table}

Dialectal pronunciation was associated with several qualitative recognition
differences. Some Jaffna Tamil utterances resulted in substitutions or
incomplete outputs, consistent with the higher CER observed for this dialect
in several models. However, the present study does not include a controlled
acoustic-phonetic analysis, and these errors cannot be attributed
conclusively to specific phonetic features or pretraining-data coverage.

Confusions between acoustically similar Tamil characters, including
\ta{ள}, \ta{ல}, \ta{ழ}, and \ta{ண}, were also observed, reflecting
the difficulty of distinguishing closely related articulatory patterns in
pronunciation-sensitive recognition. This further motivates dialect-sensitive
evaluation of multilingual ASR systems.

XLSR-53 initially produced unstable blank outputs during adaptation. After
training stabilised, the model generated comparatively reliable
transcriptions. While this behaviour may be related to the sensitivity of
CTC-based adaptation under limited word-level training data, the present
experiments do not isolate its exact cause.

\section{Discussion}

The results show that multilingual ASR performance can vary across Sri Lankan
Tamil dialect groups even when overall language-level performance appears
strong. This highlights the importance of dialect-aware evaluation, since
aggregate CER values may conceal differences across regional speech
varieties.

Whisper-Medium achieved the lowest fine-tuned CER, whereas Whisper-Large-v3
produced a higher error rate after adaptation. Importantly, the zero-shot
evaluation showed that Whisper-Large-v3 performed better before fine-tuning.
The observed difference should therefore not be interpreted as a general
model-size effect, but as model-specific sensitivity to the controlled
small-data fine-tuning protocol. More extensive model-specific
hyperparameter optimization may alter this relationship.

XLSR-53 also achieved competitive performance, outperforming MMS-1B and
approaching Whisper-Medium in several evaluation settings. This highlights
the effectiveness of self-supervised acoustic representations for
low-resource speech recognition \cite{conneau2021xlsr}.

A notable finding is the consistency of dialect-wise trends across the
evaluated models. Upcountry Tamil produced the lowest CER for every model,
whereas Colombo and Jaffna Tamil generally resulted in higher error rates.
The recurrence of this pattern across architectures suggests that the
differences are not restricted to a single ASR model. However, the present
experiments do not establish their linguistic or acoustic causes. Further
phonetic analysis is required to investigate the underlying sources of
these differences.

Dialect-wise variation was also descriptively larger than gender-wise
variation. For Whisper-Medium, the dialect-wise CER range was approximately
1.2$\times$ the gender-wise range. Since formal significance testing was not
conducted, this observation should not be interpreted as a causal or
statistically significant effect.

Taken together, these findings indicate that language-level evaluation alone
may overlook variation across speaker communities. Although modest in scale
and limited to isolated-word speech, the proposed controlled word-level
benchmark provides explicit dialect annotations that enable
pronunciation-sensitive evaluation. It should therefore be viewed as a
complementary resource rather than a substitute for sentence-level or
conversational Sri Lankan Tamil ASR corpora.

\section{Limitations}

The proposed benchmark contains approximately two hours of speech from
140 speakers and is intended for controlled dialect-sensitive ASR evaluation
rather than large-scale ASR training. It should not be viewed as a complete
representation of Sri Lankan Tamil speech.

The speaker population is limited to the 15--18 age range, and voluntary
participation resulted in some imbalance across dialect groups. The benchmark
also consists of isolated-word recordings from a 100-word vocabulary.
Although this design supports controlled analysis of pronunciation and
dialectal variation, it does not capture sentence-level context, spontaneous
speech, code-switching, conversational behaviour, or the full lexical
diversity of Sri Lankan Tamil.

Evaluation primarily relies on CER, which is suitable for measuring
fine-grained recognition errors but does not fully capture phoneme-level
confusions, semantic correctness, or performance in conversational settings.
In addition, the models were compared under a controlled fine-tuning protocol
rather than through exhaustive model-specific hyperparameter optimization;
the reported differences should therefore be interpreted within this
experimental setting.

Future work will expand speaker diversity and vocabulary coverage, improve
dialect balance, incorporate sentence-level and conversational speech, and
conduct more detailed phonetic and dialect-specific error analyses.

\section{Conclusion}

This work introduced a controlled word-level benchmark for Sri Lankan Tamil
and evaluated multilingual ASR performance across four dialect groups.
Unlike large-scale speech resources intended primarily for ASR training, the
benchmark was developed for pronunciation-sensitive evaluation in a
low-resource setting.

Under the controlled fine-tuning protocol, Whisper-Medium achieved the
lowest overall CER, while XLSR-53 also produced competitive results. The
zero-shot evaluation showed that Whisper-Large-v3 performed better before
adaptation, indicating that the observed post-fine-tuning differences are
better interpreted as adaptation sensitivity under the chosen protocol
rather than as a general model-size effect. Dialect-wise evaluation also
showed larger descriptive variation than gender-wise evaluation.

The findings demonstrate that language-level evaluation alone can overlook
variation across dialect groups. Although modest in scale and limited to
isolated-word speech, the proposed benchmark provides a complementary
resource for studying dialect-sensitive multilingual ASR on Sri Lankan
Tamil and establishes a foundation for future dialect-aware speech
recognition research.

\end{document}